\documentclass[10pt,twocolumn,letterpaper]{article}

\usepackage[pagenumbers]{cvpr}

\usepackage{cuted}

\usepackage{currfile}

\usepackage{caption}

\usepackage{microtype}

\usepackage{graphicx}
\usepackage{amsmath,amssymb}
\usepackage{multirow}
\usepackage{pifont}
\definecolor{cmarkgreen}{HTML}{2E9E4F}
\definecolor{xmarkred}{HTML}{D23B3B}
\newcommand{\cmark}{\textcolor{cmarkgreen}{\ding{51}}}
\newcommand{\xmark}{\textcolor{xmarkred}{\ding{55}}}
\newcommand{\best}[1]{\textbf{#1}}
\newcommand{\second}[1]{\underline{#1}}

\newcommand{\exo}{\mathrm{exo}}
\newcommand{\ego}{\mathrm{ego}}
\usepackage{colortbl}
\definecolor{oursbg}{RGB}{224,231,255}

\definecolor{cvprblue}{rgb}{0.21,0.49,0.74}
\usepackage[breaklinks,colorlinks,allcolors=cvprblue]{hyperref}

\def\confName{CVPR}
\def\confYear{2027}

\title{Vistral: Streaming Egocentric Video Generation Grounded in Exocentric 3D}

\author{
Yunyi Chen$^{1}$ \quad
Yang Gao$^{2}$ \quad
Wuyang Li$^{2}$ \quad
Yu-Cheng Chou$^{3}$ \quad
Xingrui Wang$^{3}$ \\
Jiahao Wang$^{3}$ \quad
Jinghao Zheng$^{2}$ \quad
Shengze Jiang$^{2}$ \quad
Alexandre Alahi$^{2}$ \\[0.6em]
$^{1}$Eindhoven University of Technology \quad
$^{2}$EPFL \quad
$^{3}$Johns Hopkins University
}

\begin{document}
\twocolumn[{%
\renewcommand\twocolumn[1][]{#1}%
\maketitle
\begin{center}
  \centering
  \includegraphics[width=\linewidth]{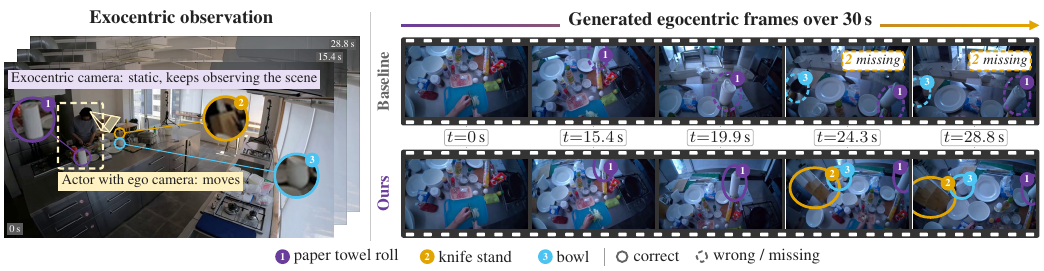}
  \vspace{-1.2em}
  \captionof{figure}{\textbf{Vistral keeps content outside the first egocentric frame consistent with the real scene.}
  Left: the static exocentric view. Right: 30-second egocentric roll-outs from the first egocentric frame.
  The paper towel roll~\textcolor[HTML]{6A3D9A}{\ding{182}}, knife stand~\textcolor[HTML]{E2A400}{\ding{183}} and bowl~\textcolor[HTML]{4CC3F0}{\ding{184}} lie outside the first egocentric frame but are seen by the exocentric camera.
  The same backbone without exocentric input (w/o exo) hallucinates them (dashed): the roll becomes a cup, the bowl turns gray and the knife stand is missing.
  Vistral generates all three as observed (solid).}
  \label{fig:teaser}
\end{center}
\vspace{0.6em}
}]
\begin{abstract}
Video generation models often synthesize visually plausible yet scene-inconsistent content, hallucinating unobserved regions from learned priors. Over long autoregressive roll-outs, these hallucinations compound and cause the generated video to drift away from the actual environment. A simultaneous third-person exocentric video provides an independent observation of the physical scene that can ground first-person egocentric generation in reality. However, bridging the extreme viewpoint gap between third- and first-person cameras while maintaining this grounding over long horizons remains challenging. We present Vistral, a reality-grounded streaming exo-to-ego video generator. Given an initial egocentric frame and a target camera trajectory, Vistral lifts the exocentric video into a cached 3D point cloud once and renders it into each target egocentric view chunk by chunk. These rendered observations are injected into the history pathway of a frozen autoregressive video diffusion model at the temporal positions of the frames being denoised.  Because every chunk is re-rendered directly from the observed 3D scene rather than prior generated frames, the grounding signal does not depend on the generated history, reducing long-horizon drift.
On Ego-Exo4D, Vistral achieves the best image fidelity (PSNR, SSIM, LPIPS and CLIP-I) on both seen and unseen clips. Over 30-second roll-outs, it reduces FID by 32.4\% (from 102.3 to 69.2) relative to autoregressive EgoX and depth error by 31\% relative to the strongest baseline, and, compared with the same Helios backbone without exocentric input, it reduces FID by 21\% and 3D point-tracking error by 53\%. With the exocentric geometry cached, it generates a 30-second clip in 1.7 minutes on a single H100 GPU.

\end{abstract}

\section{Introduction}
\label{sec:intro}

Image-to-video (I2V) models~\cite{blattmann2023svd,yang2024cogvideox,hacohen2024ltx,wan2025wan} have made rapid progress in generating visually plausible videos from a single image.
Beyond visual synthesis, generating egocentric videos that faithfully reflect the physical environment is important for applications such as embodied navigation, action planning, and interactive simulation~\cite{bar2024navigation,Pallotta_2026_CVPR}. However, generation becomes challenging when an initial egocentric frame provides only a partial observation of the physical environment, since regions outside its field of view and objects hidden by occlusion remain unknown to the model.
As a result, the model tends to hallucinate these regions from learned priors, producing content that looks plausible but is not necessarily consistent with the actual scene.
This problem compounds in long-horizon autoregressive generation, where each chunk is conditioned on previous outputs~\cite{yuan2026helios,xiao2025worldmem}: once a hallucinated element enters the generated history, later predictions can reinforce and propagate it, and the video progressively drifts away from the real environment.

A natural remedy is to give the generator observations beyond the initial egocentric view.
A simultaneous exocentric (third-person) video offers exactly such information: recorded from an independent viewpoint, it reveals objects and scene regions unavailable to the egocentric camera and provides direct evidence of the physical environment rather than a learned prior (\cref{fig:teaser}).
However, simply providing this exocentric video to the generator is not sufficient.
Spatially, the large viewpoint gap between the two cameras makes correspondences hard to establish; temporally, the scene information must stay aligned with the frames being generated as the egocentric camera moves.

Existing methods tackle this problem from two directions.
One line of work focuses on maintaining long-horizon consistency.
Long-video and world models equip the generator with a memory of past frames~\cite{xiao2025worldmem} or a 3D cache of the scene~\cite{huang2025voyager,ren2025gen3c}.
However, this memory is built from generated content or the input image, so it keeps the video consistent with itself rather than grounding it in the physical scene.
Another line of work focuses on introducing evidence from another view.
EgoX~\cite{kang2026egox} renders the exocentric scene into the egocentric viewpoint through 3D and conditions a pretrained I2V model on it, and ReCamMaster~\cite{bai2025recammaster}, WorldWander~\cite{song2025worldwander} and TrajectoryCrafter~\cite{yu2025trajectorycrafter} similarly condition on the source view.
However, these methods encode the evidence once for a single fixed-length clip and keep no egocentric generation history, so it does not reach the frames of a continuing roll-out.
As a result, the physical evidence provided by the exocentric camera remains underused in long egocentric generation.

The key insight behind our work is that exocentric evidence remains useful throughout a roll-out only if it is kept as a persistent 3D scene and re-aligned with every chunk, rather than encoded once as a fixed condition.
To this end, we propose \textbf{Vistral} (\cref{fig:overview}), a streaming egocentric generator built on a frozen autoregressive video diffusion backbone (Helios~\cite{yuan2026helios}).
Vistral lifts the exocentric video into a 3D scene cache once with a pretrained reconstruction model~\cite{wang2025pi3} and, for every chunk, renders the cache along the egocentric trajectory.
Each rendering enters the backbone through the pathway it already uses to read past frames, but at the temporal position of the frame it was rendered for, so that it constrains that frame rather than being read as past context~\cite{wang2026warpashistory}. Unlike EgoX, which conditions each fixed-length clip independently, Vistral keeps a persistent, observation-grounded 3D condition across autoregressive chunks, aligned with every generated frame.
Only reconstructed regions are kept, leaving the hands and occluded regions to the generator.
Because these renderings are derived from the observed scene rather than from generated frames, they remain independent of earlier predictions and help reduce error accumulation over long roll-outs. Our contributions are:
\begin{itemize}
  \item We introduce \textbf{reality-grounded egocentric video generation}, which uses exocentric observations as external scene evidence, achieving the best image fidelity among five baselines on both seen and unseen clips of Ego-Exo4D.
  \item We propose a \textbf{persistent, frame-aligned 3D grounding mechanism} for streaming generation; over 30-second roll-outs, it reduces FID by 32.4\% (from 102.3 to 69.2) relative to autoregressive EgoX and depth error by 31\% relative to the strongest baseline.
  \item We introduce an \textbf{exocentric 3D scene cache} that is built once and reused across all chunks, so the exocentric video is reconstructed only once per roll-out, achieving a $3.18\times$ speedup for 30-second clip generation on a single H100 GPU.
\end{itemize}
\section{Related Work}
\label{sec:related}

\subsection{Exo-to-Ego Generation}
Exo-to-ego generation uses exocentric observations to inform the synthesis of the egocentric view, which paired datasets such as Ego-Exo4D~\cite{grauman2024egoexo4d} make possible to learn.
Early methods train dedicated generators on exocentric cues such as 3D-aware features~\cite{cheng2024fourdiff} or rich exocentric observations~\cite{park2025egoworld}, or lift the egocentric perspective from exocentric videos~\cite{luo2024putmyself}.
Recent methods adapt pretrained video diffusion models to exocentric conditions~\cite{liu2024exo2ego,xu2025egoexogen,kang2026egox,mahdi2025exo2egosyn,song2025worldwander}; EgoX~\cite{kang2026egox}, for instance, concatenates the exocentric and egocentric latents so that self-attention transfers appearance between views.
Together, these works show that exocentric information can supply scene content that egocentric generation cannot infer on its own.
However, they apply it to a fixed-length clip and do not address how to keep it effective throughout a long, streaming generation, where egocentric generation needs it most.
We use the exocentric observation as a grounding signal for every chunk of a streaming generation.

\subsection{Long-Horizon Video Generation}
Autoregressive video models generate long videos chunk by chunk, conditioning each chunk on previously generated frames; Helios~\cite{yuan2026helios} distills such a model for real-time long video generation, and world models extend this scheme to interactive exploration~\cite{agarwal2025cosmos,mao2025yume,ye2025yan}.
Because each chunk depends on earlier outputs, errors compound over long roll-outs.
Memory-based methods mitigate this by retrieving past frames~\cite{xiao2025worldmem} or by maintaining a 3D cache of the scene~\cite{huang2025voyager,ren2025gen3c}.
However, their memory is built from generated content or from a few input images, so it keeps the video consistent with itself rather than with a real recording.
In none of them does information from outside the generated video enter the roll-out; our cache supplies this information from an independent observation of the real scene, so it grounds each chunk instead of only preserving consistency.

\subsection{Camera-Controlled Generation}
Pretrained video diffusion models~\cite{blattmann2023svd,yang2024cogvideox,hacohen2024ltx,wan2025wan,chen2025sanavideo} are steered by auxiliary inputs such as depth, images or reference videos~\cite{zhang2023controlnet,jiang2025vace,kim2025temporal,chen2025humo,xue2025standin}.
Camera-controlled generation, a prominent case, conditions the model either on camera parameters, encoded as raw extrinsics or Pl\"ucker coordinates~\cite{bahmani2025ac3d,bai2025recammaster,luo2025camclonemaster}, or on renderings of an intermediate 3D representation from the target camera~\cite{yu2024viewcrafter,yu2025trajectorycrafter,li2025realcam,wang2025epic}, which give a stronger spatial prior.
Warp-as-History~\cite{wang2026warpashistory} injects such warped observations through the history pathway of a frozen autoregressive model, at the positions of the frames being denoised.
We adopt this interface, but the warped observation comes from a separate, static exocentric view that is lifted to 3D once and cached, rather than from earlier frames of the same video under moderate viewpoint changes; this carries exocentric information across the extreme exocentric-to-egocentric gap into every chunk.

\section{Preliminaries}
\label{sec:prelim}

\subsection{Problem Setting}
Given a third-person video $V^{\exo}=(x^{\exo}_1,\dots,x^{\exo}_T)$ that observes an activity, a target first-person camera trajectory $C^{\ego}=(c_1,\dots,c_T)$ and the first egocentric frame $x^{\ego}_1$, optionally with a text prompt $p$, we aim to generate the egocentric video $V^{\ego}=(x^{\ego}_1,\dots,x^{\ego}_T)$ seen by a head-mounted camera that follows $C^{\ego}$~\cite{kang2026egox}.
$V^{\exo}$ serves as the observation of the real scene in which the egocentric video is grounded, and $x^{\ego}_1$ fixes the initial egocentric appearance.
We generate $V^{\ego}$ autoregressively in chunks of $K$ frames, which allows streaming generation of arbitrarily long sequences.
Following EgoX~\cite{kang2026egox}, all cameras are expressed in the metric world frame of the Ego-Exo4D calibration~\cite{grauman2024egoexo4d}: the static exocentric camera has fixed intrinsics and extrinsics, and $C^{\ego}$ is the head-mounted camera trajectory provided by the dataset.
The text prompt $p$ is the caption released with the EgoX split, generated by a vision--language model from the exocentric frames.
Streaming refers to the generation side: the exocentric video is observed in full before generation starts and is processed once (\cref{sec:warp}).

\subsection{Backbone}
We build on Helios~\cite{yuan2026helios}, a distilled autoregressive video diffusion model that generates long videos chunk by chunk.
Frames are encoded by a VAE and patchified into latent tokens.
Helios is trained with flow matching: for clean latents $z_0$, noise $\epsilon\sim\mathcal{N}(0,I)$ and level $\sigma\in[0,1]$, the network $v_\theta$ predicts the velocity $\epsilon-z_0$ from the interpolant $z_\sigma=(1-\sigma)z_0+\sigma\epsilon$, and a distilled few-step sampler integrates it at inference.
Each chunk is conditioned on clean tokens of earlier frames.
Let $E(\cdot)$ denote the frozen VAE encoder followed by patchification, and let every token $e$ carry a temporal RoPE index $\pi(e)$~\cite{su2024roformer}, which tells the model whether $e$ is past context or part of the chunk being denoised.
For a chunk $X_{t:t+K}$ of $K$ frames starting at time $t$ and a set of reference frames $R_t$ taken from before $t$, Helios samples
\begin{equation}
\begin{aligned}
H_t &= \big\{\,(e,\pi(e)) \;\big|\; e\in E(R_t)\,\big\},\\
X_{t:t+K} &\sim p_\theta\big(\cdot \mid H_t,\, p\big),
\end{aligned}
\label{eq:hist}
\end{equation}
where $p_\theta$ is the sampling distribution of the model with its sampler and every index $\pi(e)$ precedes $t$.
We keep this backbone frozen and condition it only through such token sets.

\subsection{Frame-Aligned History}
\label{sec:prelim_hist}
The same token set can also carry evidence about the frames being generated rather than about the past~\cite{wang2026warpashistory}.
Let $W=(w_t,\dots,w_{t+K-1})$ be a video aligned frame by frame with the target chunk, for instance observations rendered into the target cameras, and let $\bar M(e)\in[0,1]$ be the fraction of valid pixels covered by token $e$.
We place every sufficiently supported token of $W$ at the index of the target frame it depicts, $\pi^{\star}(e)$, rather than at a past index:
\begin{equation}
\tilde{H}_t=\big\{\,(e,\pi^{\star}(e)) \;\big|\; e\in E(W),\ \bar M(e)\ge\tau\,\big\}.
\label{eq:warphist}
\end{equation}
Sharing the index of the target frame makes a token constrain that frame instead of being read as past context, and the threshold $\tau$ leaves regions without support to the pretrained prior.
Since $\tilde{H}_t$ is a token set of the same kind as $H_t$, the two are simply merged, and the chunk is sampled from $p_\theta(\cdot\mid H_t\cup\tilde{H}_t,p)$.
\Cref{sec:method} instantiates $W$ with the exocentric scene rendered along $C^{\ego}$.

\section{Method}
\label{sec:method}

\begin{figure*}[t]
  \centering
  \includegraphics[width=\linewidth]{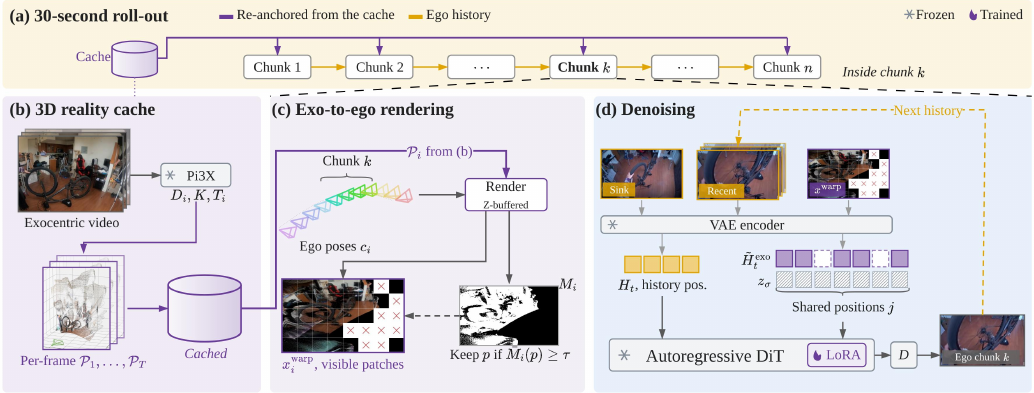}
  \caption{\textbf{Overview of Vistral.}
  (a)~A 30-second video is generated chunk by chunk; each chunk continues from the egocentric history (yellow) and is re-anchored from a 3D cache built once per video (purple).
  (b)~Pi3X lifts every exocentric frame to a point cloud $\mathcal{P}_i$, which is cached.
  (c)~For chunk $k$, the cached points are rendered with z-buffering along the egocentric poses $c_i$, giving warped frames $x^{\mathrm{warp}}_i$ and validity masks $M_i$; patches with $\bar M_i(p)<\tau$ are dropped.
  (d)~The frozen autoregressive DiT (Helios~\cite{yuan2026helios}) receives the sink and recent frames at history positions, and the visible warp tokens $\tilde H^{\mathrm{exo}}_t$ and noisy tokens $z_\sigma$ at shared target positions $j$.
  Only a LoRA is trained.}
  \label{fig:overview}
\end{figure*}

Given the exocentric video, the first egocentric frame and the egocentric camera trajectory, Vistral generates the egocentric video chunk by chunk and grounds each chunk in the observed exocentric geometry.
As illustrated in \cref{fig:overview}a, Vistral employs three complementary components:
1)~an \emph{exocentric 3D scene cache} lifts the exocentric video to metric point clouds once per video and reuses them for every chunk (\cref{sec:warp}, \cref{fig:overview}b);
2)~\emph{per-chunk rendering} renders the cache into the egocentric camera of every frame in the current chunk and discards regions that the exocentric camera did not observe (\cref{sec:render}, \cref{fig:overview}c);
3)~a \emph{grounded history} conditions each generated frame on its exocentric rendering by inserting the rendering into the backbone's history at that frame's position (\cref{sec:pseudohist,sec:stream}, \cref{fig:overview}d).
The backbone is kept frozen, and we train a LoRA to adapt it to this conditioning (\cref{sec:train}).

\subsection{Exocentric 3D Scene Cache}
\label{sec:warp}
The backbone can only use exocentric evidence that is expressed in the egocentric camera, and the two cameras are separated by an extreme change of pose: one is static and third-person, the other head-mounted and moving.
Image-space transfer cannot bridge this gap, so we move the evidence through 3D.
Camera geometry is taken from the dataset calibration (\cref{sec:prelim}), so only depth has to be estimated.
For every exocentric frame $x^{\exo}_i$, the metric depth head of Pi3X, the extended release of $\pi^3$~\cite{wang2025pi3} with approximately metric scale, predicts a depth map $D^{\exo}_i$; to keep the scale consistent over time, each map is rescaled by $s_i$, the median ratio between the first-frame depth and $D^{\exo}_i$ over their common valid pixels after discarding the outer 10\% of ratios on each side.
We then unproject each frame into its own point cloud
\begin{equation}
\begin{aligned}
\mathbf{q}_i(u,v) &= \kappa_{\exo}^{-1}\big(u,v;\,s_i D^{\exo}_i(u,v)\big),\\
\mathcal{P}_i &= \big\{\,T_{\mathrm{w}\leftarrow\exo}\,\mathbf{q}_i(u,v) \;\big|\; (u,v)\in\Omega\,\big\},
\end{aligned}
\label{eq:lift}
\end{equation}
where $\kappa_{\exo}^{-1}$ back-projects pixel $(u,v)$ at the given depth with the calibrated Kannala--Brandt fisheye model of the exocentric GoPro, $T_{\mathrm{w}\leftarrow\exo}$ is its calibrated extrinsic and $\Omega$ is the exocentric image domain.
Working in the native fisheye geometry avoids undistortion, which would discard the wide periphery that the egocentric camera often looks into.
Keeping one cloud per frame places the moving actor and the objects it manipulates where they are at that time, so no static-scene assumption is needed.
The clouds $\{\mathcal{P}_i\}_{i=1}^{T}$ depend only on the exocentric video, so we compute them once per video and cache them; every later chunk reuses the cache instead of rerunning the reconstruction model.

\subsection{Per-Chunk Rendering}
\label{sec:render}
For a chunk covering frames $t{:}t{+}K$, each cached cloud is rendered into the egocentric camera $c_i$ of the same time with a z-buffered point renderer.
The pose of $c_i$ is the dataset's closed-loop trajectory of the Aria headset, interpolated at the frame timestamp (spherical interpolation for rotation, linear for translation) and composed with the device-to-RGB-camera extrinsic; points are projected with the calibrated Aria fisheye model, so the rendering shares the distortion of the target egocentric frames.
The renderer yields a rendered frame and a binary validity mask:
\begin{equation}
\begin{aligned}
\big(x^{\mathrm{warp}}_i,\,M_i\big) &= \mathrm{Render}(\mathcal{P}_i,\,c_i),\\
W^{\exo\rightarrow\ego} &= \big(x^{\mathrm{warp}}_t,\dots,x^{\mathrm{warp}}_{t+K-1}\big).
\end{aligned}
\label{eq:render}
\end{equation}
Here $M_i(u',v')=1$ if a surface point projects to pixel $(u',v')$ with valid depth and $0$ otherwise.
$W^{\exo\rightarrow\ego}$ is aligned frame by frame with the chunk to generate and instantiates $W$ in \cref{eq:warphist}; it carries the observed appearance of the scene and, implicitly, the motion of the egocentric camera.
We keep this stage deliberately simple: one geometry model and the full reconstructed scene, without fusing depth estimates or masking the dynamic foreground~\cite{kang2026egox}.
Across such a large baseline the rendering is always incomplete, since the hands, the near field and regions hidden from the exocentric camera are empty or wrong.
We do not repair them here; the next stage decides which rendered content to trust.

\subsection{Grounded History}
\label{sec:pseudohist}
The rendering must constrain the frame it was rendered for, at every point of a long roll-out.
A concatenated condition~\cite{kang2026egox} is attached to one input window, so we instead inject $W^{\exo\rightarrow\ego}$ through the native history pathway of the backbone, which every chunk reads.
The rendered frames are encoded by the frozen VAE and patch embedding and placed at the indices of the target frames they depict, as in \cref{eq:warphist}.
Because they share these indices, the backbone reads them as evidence about the frames being denoised rather than as past context.
The validity masks $M_i$ are pooled to the latent grid, and tokens with $\bar M(e)<\tau$ (we use $\tau=0.1$) are dropped, which makes holes in the rendering resemble the incomplete histories seen in pretraining.
The resulting grounded history $\tilde{H}^{\exo}_t$ is \cref{eq:warphist} with $W=W^{\exo\rightarrow\ego}$.
The model therefore transfers exocentric content where geometry supports it and synthesizes the remaining regions from its prior.

\subsection{Streaming Generation}
\label{sec:stream}
Grounding keeps each chunk faithful to the scene but does not by itself make consecutive chunks agree.
Temporal continuity comes from the egocentric frames already generated, which are fed back as ordinary history.
The reference frames are a persistent \emph{sink}, the given first egocentric frame $x^{\ego}_1$, kept for all chunks and never updated, and the generated frames before $t$, $\hat{X}^{\ego}_{<t}$.
Helios packs the latter into its native multi-scale history of short-, mid- and long-range buffers of 1, 2 and 16 previous latent frames, so that each 33-frame chunk (9 latent frames) is denoised at temporal positions after the sink and these 19 history latents.
Each chunk is sampled from
\begin{equation}
\begin{aligned}
R_t &= \big(x^{\ego}_1,\ \hat{X}^{\ego}_{<t}\big),\\
X^{\ego}_{t:t+K} &\sim p_\theta\big(\cdot \mid H_t\cup\tilde{H}^{\exo}_t,\,p\big),
\end{aligned}
\label{eq:stream}
\end{equation}
with $H_t$ built from $R_t$ as in \cref{eq:hist}.
The two conditions play complementary roles.
$H_t$ occupies history positions and supplies continuity with what was generated before, while $\tilde{H}^{\exo}_t$ occupies the target positions and ties the current chunk to the observed scene.
Because $\tilde{H}^{\exo}_t$ is rendered anew from the cache for every chunk, it does not depend on earlier generated chunks, which reduces drift over long roll-outs.

\subsection{Training and Inference}
\label{sec:train}

\paragraph{Training.}
We keep the VAE, the patch embedding and the Helios backbone frozen and train a low-rank update~\cite{hu2022lora} of rank $r$ on the query, key, value and output projections of the self-attention (\texttt{attn1}) and cross-attention (\texttt{attn2}) layers, so that the backbone learns to read the grounded history without losing its pretrained prior.
With the flow-matching notation of \cref{sec:prelim}, we minimize
\begin{equation}
\mathcal{L}=\mathbb{E}_{z_0,\epsilon,\sigma,t}\Big\|\,v_\theta\big(z_\sigma,\sigma;\,H_t\cup\tilde{H}^{\exo}_t,p\big)-(\epsilon-z_0)\,\Big\|_2^2
\label{eq:loss}
\end{equation}
on the noisy egocentric target tokens only; the grounded and temporal history tokens are clean conditioning and are not denoised.
At inference the backbone conditions on its own generations, whereas in training it sees ground-truth history.
We narrow this gap by perturbing the recent-history frames during training in the way generated frames drift, with random brightness, contrast and color jitter and additive Gaussian noise of strength $\lambda_{\mathrm{aug}}$.

\paragraph{Inference.}
The scene cache is built once before the first chunk; each chunk then renders the cache along its egocentric cameras, is denoised with the distilled few-step sampler of Helios, and is appended to the history of the next chunk.
The grounded history and the LoRA act in the first, lowest-resolution sampling stage, which fixes the scene layout, and the later refinement stages use the native path.
\section{Experiments}
\label{sec:exp}

\begin{figure}[t]
  \centering
  \includegraphics[width=\linewidth]{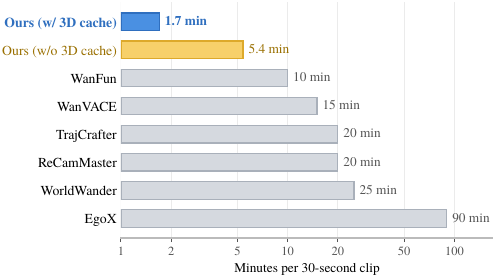}
  \caption{\textbf{Vistral generates a 30-second clip faster than every baseline.}
  Wall-clock time per 30-second egocentric clip on an NVIDIA H100, log scale.
  Without a 3D cache, Vistral first reconstructs the exocentric video with Pi3X (3.7 minutes), so its time is end to end; with the 3D cache, this reconstruction is reused from an earlier roll-out of the same scene.
  Methods differ in model size and resolution, so the comparison is between complete systems rather than at equal compute.}
  \label{fig:speed}
\end{figure}

\begin{table*}[t]
\centering
\caption{\textbf{Under the clip-level protocol of EgoX, Vistral achieves the best image fidelity in seen and unseen scenes.}
Baseline numbers are taken from EgoX~\cite{kang2026egox}, which fine-tunes TrajectoryCrafter, Wan Fun Control and Wan VACE on the same training data.
Wan VACE scores highest on temporal stability because its outputs are nearly static (lowest Dynamic Degree).
TF: Temporal Flickering, MS: Motion Smoothness, DD: Dynamic Degree.
Best in \textbf{bold}, second best \underline{underlined}.}
\label{tab:main}
\small
\setlength{\tabcolsep}{3.6pt}
\resizebox{\linewidth}{!}{%
\begin{tabular}{llccccccccccc}
\toprule
& & \multicolumn{4}{c}{Image criteria} & \multicolumn{3}{c}{Object criteria} & \multicolumn{4}{c}{Video criteria}\\
\cmidrule(lr){3-6}\cmidrule(lr){7-9}\cmidrule(lr){10-13}
Scenario & Method & PSNR $\uparrow$ & SSIM $\uparrow$ & LPIPS $\downarrow$ & CLIP-I $\uparrow$ & LocErr $\downarrow$ & IoU $\uparrow$ & Contour $\uparrow$ & FVD $\downarrow$ & TF $\uparrow$ & MS $\uparrow$ & DD $\uparrow$ \\
\midrule
\multirow{6}{*}{Seen} & Exo2Ego-V~\cite{liu2024exo2ego} & 14.53 & 0.384 & 0.569 & 0.774 & 156.66 & 0.074 & 0.364 & 622.47 & 0.960 & 0.966 & \second{0.985} \\
 & TrajectoryCrafter~\cite{yu2025trajectorycrafter} & 13.05 & 0.375 & 0.606 & 0.780 & \second{100.74} & 0.128 & \second{0.427} & 546.09 & 0.960 & 0.980 & 0.947 \\
 & Wan Fun Control~\cite{wan2025wan} & 12.25 & 0.463 & 0.617 & 0.810 & 112.57 & 0.076 & 0.417 & 595.07 & 0.968 & 0.980 & 0.901 \\
 & Wan VACE~\cite{jiang2025vace} & 12.95 & 0.413 & 0.626 & 0.829 & 109.62 & 0.114 & 0.376 & 508.69 & \best{0.989} & \best{0.994} & 0.673 \\
 & EgoX~\cite{kang2026egox} & \second{16.05} & \second{0.556} & \second{0.498} & \second{0.896} & \best{61.81} & \best{0.363} & \best{0.546} & \best{184.47} & \second{0.977} & \second{0.990} & 0.974 \\
\rowcolor{oursbg}\cellcolor{white} & Vistral (Ours) & \best{16.74} & \best{0.578} & \best{0.446} & \best{0.897} & 143.30 & \second{0.204} & 0.269 & \second{211.00} & 0.970 & 0.987 & \best{0.990} \\
\midrule
\multirow{6}{*}{Unseen} & Exo2Ego-V~\cite{liu2024exo2ego} & 12.70 & 0.439 & 0.597 & 0.679 & 214.32 & 0.003 & 0.296 & 1283.50 & 0.971 & 0.976 & 0.978 \\
 & TrajectoryCrafter~\cite{yu2025trajectorycrafter} & 12.24 & 0.297 & 0.619 & 0.778 & 192.16 & 0.039 & 0.301 & 821.71 & 0.966 & 0.984 & 0.944 \\
 & Wan Fun Control~\cite{wan2025wan} & 13.59 & 0.439 & 0.604 & 0.799 & 191.40 & 0.042 & \second{0.329} & 968.78 & 0.971 & 0.985 & 0.944 \\
 & Wan VACE~\cite{jiang2025vace} & 12.17 & 0.345 & 0.638 & 0.820 & 191.97 & 0.038 & 0.314 & 1045.45 & \best{0.995} & \best{0.996} & 0.427 \\
 & EgoX~\cite{kang2026egox} & \second{14.38} & \second{0.457} & \second{0.552} & \second{0.877} & \best{149.93} & \second{0.092} & \best{0.481} & \best{440.64} & \second{0.981} & \second{0.992} & \second{0.989} \\
\rowcolor{oursbg}\cellcolor{white} & Vistral (Ours) & \best{15.77} & \best{0.498} & \best{0.463} & \best{0.897} & \second{152.30} & \best{0.167} & 0.263 & \second{450.30} & 0.976 & 0.990 & \best{0.998} \\
\bottomrule
\end{tabular}}
\end{table*}

We first describe the setup (\cref{sec:setup}), then compare Vistral with prior methods quantitatively (\cref{sec:quant}) and qualitatively (\cref{sec:qual}), ablate its components (\cref{sec:ablation}) and report its efficiency (\cref{sec:efficiency}).

\subsection{Experimental Setup}
\label{sec:setup}

\paragraph{Dataset.}
We use the Ego-Exo4D~\cite{grauman2024egoexo4d} split of EgoX~\cite{kang2026egox}: of 4,000 curated exo--ego clips, 3,600 are used for training and 400 held-out \emph{Seen} clips for testing.
A further 100 \emph{Unseen} clips, excluded from training, come from activities such as biking, cooking, basketball, music and omelet preparation.
We evaluate in two settings: single clips under the protocol of EgoX (\cref{tab:main}), and full 30-second roll-outs on the unseen clips (\cref{tab:unseen}).

\paragraph{Baselines.}
EgoX~\cite{kang2026egox} is the strongest prior exo-to-ego generator; it conditions Wan2.1-I2V-14B~\cite{wan2025wan} on the exocentric view and a rendered egocentric prior by latent concatenation.
We also compare with Exo2Ego-V~\cite{liu2024exo2ego} and adapt the camera-controlled generators TrajectoryCrafter~\cite{yu2025trajectorycrafter}, Wan Fun Control~\cite{wan2025wan} and Wan VACE~\cite{jiang2025vace}, the last of which receives our exocentric warp; for the roll-outs we add ReCamMaster~\cite{bai2025recammaster} and WorldWander~\cite{song2025worldwander}, while ViewCrafter~\cite{yu2024viewcrafter} fails on our clips and is omitted.
None of them supports 30-second generation natively: EgoX, Wan Fun Control and Wan VACE are rolled out autoregressively, seeding each chunk with the last generated frame of the previous one (EgoX-AR for EgoX), and the others generate independent 49-frame windows that are concatenated.
In the roll-outs, Vistral, Wan Fun Control and Wan VACE receive the first ground-truth egocentric frame, and Vistral, EgoX-AR, TrajectoryCrafter, ReCamMaster and WorldWander receive the ground-truth egocentric trajectory.

\begin{figure}[!tb]
  \centering
  \includegraphics[width=\linewidth]{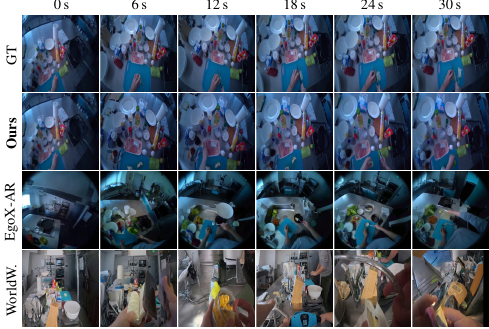}
  \vspace{-1.4em}
  \caption{\textbf{Qualitative comparison over a 30-second roll-out on an unseen scene.}
    Vistral keeps the real scene layout to the end; EgoX-AR generates a different part of the kitchen and WorldWander changes the scene between windows. EgoX-AR generates a different part of the kitchen, and WorldWander changes the scene content between its windows.}
  \label{fig:qual}
  \vspace{-0.8em}
\end{figure}

\begin{table*}[t]
\centering
\caption{\textbf{Over 30-second roll-outs on unseen scenes, Vistral improves visual quality, scene geometry and content transfer.}
Geometry and camera metrics compare each generation with Pi3~\cite{wang2025pi3} reconstructions of the ground-truth egocentric video after Sim(3) alignment, so they measure consistency with that reconstruction rather than metric accuracy.
All methods are evaluated on the full set of unseen clips; depth and normal errors are medians and all other metrics are means.
Best in \textbf{bold}, second best \underline{underlined}.}
\label{tab:unseen}
\small
\setlength{\tabcolsep}{5pt}
\setlength{\aboverulesep}{0pt}
\setlength{\belowrulesep}{0pt}
\renewcommand{\arraystretch}{1.05}
\newcommand{\grp}[1]{\multicolumn{7}{l}{\textit{#1}} & \\}
\resizebox{\linewidth}{!}{%
\begin{tabular}{l*{6}{c}>{\columncolor{oursbg}}c}
\toprule
Metric & EgoX-AR~\cite{kang2026egox} & WanFun~\cite{wan2025wan} & TrajCrafter~\cite{yu2025trajectorycrafter} & ReCamMaster~\cite{bai2025recammaster} & WorldWander~\cite{song2025worldwander} & WanVACE~\cite{jiang2025vace} & \textbf{Ours} \\
Ego conditioning & \xmark & \cmark & \xmark & \xmark & \xmark & \cmark & \cmark \\
\midrule
\grp{Visual quality}
DreamSim $\downarrow$ & \second{0.344} & 0.562 & 0.480 & 0.465 & 0.533 & 0.628 & \best{0.208} \\
FID $\downarrow$ & \second{102.3} & 183.2 & 149.9 & 153.0 & 176.8 & 200.0 & \best{69.2} \\
\midrule
\grp{3D geometry}
Depth AbsRel $\downarrow$ & 0.250 & 0.252 & 0.279 & 0.258 & \second{0.228} & 0.238 & \best{0.158} \\
Depth RMSE $\downarrow$ & 0.565 & \second{0.526} & 0.628 & 0.607 & 0.554 & 0.583 & \best{0.451} \\
Depth SILog $\downarrow$ & 28.1 & 28.8 & 30.5 & 28.5 & \second{26.0} & 27.3 & \best{21.9} \\
Depth $\delta_1$ $\uparrow$ & 0.655 & \second{0.668} & 0.625 & 0.634 & 0.650 & 0.660 & \best{0.809} \\
Normal ($^\circ$) $\downarrow$ & 56.4 & 54.1 & 64.8 & 64.0 & 65.0 & \second{53.6} & \best{45.9} \\
\midrule
\grp{Camera motion}
ATE $\downarrow$ & \second{0.167} & 0.172 & 0.173 & 0.174 & 0.187 & 0.168 & \best{0.144} \\
FDE $\downarrow$ & 0.137 & 0.132 & 0.132 & 0.130 & \best{0.097} & \second{0.116} & 0.163 \\
RPEt $\downarrow$ & \second{0.027} & \second{0.027} & 0.028 & 0.028 & 0.032 & \second{0.027} & \best{0.023} \\
RotErr ($^\circ$) $\downarrow$ & 1.002 & \second{0.893} & 2.800 & 1.630 & 2.132 & 1.172 & \best{0.699} \\
\midrule
\grp{Exo$\rightarrow$ego transfer}
Transfer-correct (\%) $\uparrow$ & 66.4 & \second{68.1} & 64.1 & 65.4 & 67.2 & 67.7 & \best{76.2} \\
\bottomrule
\end{tabular}}
\end{table*}
\paragraph{Metrics.}
For clips, \emph{image} metrics measure per-frame fidelity: PSNR, SSIM, LPIPS~\cite{zhang2018lpips} and CLIP image similarity (CLIP-I); their absolute values are low for every method, because regions that the exocentric camera never sees can be plausible without matching the ground truth.
\emph{Object} metrics follow the object-level protocol of Ego-Exo4D~\cite{grauman2024egoexo4d}: objects are tracked with SAM2~\cite{ravi2025sam2}, matched to the ground truth on the first frame by DINOv3~\cite{simeoni2025dinov3} similarity, and scored by box-center distance (LocErr), IoU and contour accuracy (Contour).
\emph{Video} metrics are FVD~\cite{unterthiner2018fvd} and the reference-free VBench~\cite{huang2024vbench} dimensions Temporal Flickering, Motion Smoothness and Dynamic Degree.
For roll-outs, we report DreamSim~\cite{fu2023dreamsim} and FID~\cite{heusel2017fid} (pooled over all frames), depth, normal and camera errors against Pi3~\cite{wang2025pi3} reconstructions of the ground truth, and EPE3D, which tracks a $16\times16$ grid of points with CoTracker3~\cite{karaev2025cotracker3} in the generated and ground-truth videos, lifts the tracks to 3D with Pi3X point maps, aligns the two by a Sim(3) fit of the camera trajectories and averages the end-point error normalized by the ground-truth scene diameter, and Transfer-correct, a metric we propose to measure whether exocentric content reaches the right place: within the pixels covered by the exocentric warp, generated and ground-truth depths from Pi3 are aligned per frame by an affine fit, a pixel counts as correct when $\max(\hat d/d,\,d/\hat d)<1.25$, and the score is the fraction of correct pixels, averaged over frames and clips.
All outputs are resized to $256\times256$ and aligned frame by frame before evaluation.

\paragraph{Implementation details.}
Vistral fine-tunes the distilled Helios backbone~\cite{yuan2026helios} with a rank-128 LoRA on the self- and cross-attention projections, at $384\times640$ resolution with 33-frame chunks, for 5,000 steps (about 6.4 hours on 4 NVIDIA H100 GPUs).
A 30-second clip is generated as 15 consecutive chunks with a sink frame, recent-history augmentation ($\lambda_{\mathrm{aug}}=0.25$) and visible-token threshold $\tau=0.1$.

\subsection{Quantitative Results}
\label{sec:quant}
\label{sec:main}
\label{sec:unseen}

\paragraph{Clip-level comparison.}
Vistral achieves the best image fidelity in both seen and unseen scenes, ranking first on all four image metrics (\cref{tab:main}), but not on the object and video metrics.
On unseen scenes it raises PSNR from 14.38 to 15.77 and lowers LPIPS from 0.552 to 0.463 relative to EgoX, and it outperforms the camera-controlled generators by a wider margin.
EgoX remains better on FVD (184.5 \vs 211.0 seen; 440.6 \vs 450.3 unseen) and on object-level localization: Vistral has the lowest Contour in both splits and, on seen scenes, more than twice the LocErr of EgoX (143.3 \vs 61.8), which we discuss in \cref{sec:limitations}.

\begin{table}[!tb]
\centering
\caption{\textbf{Controlled conditioning ablation on the same backbone.}
All variants share the backbone, training and roll-out protocol. DSim: DreamSim. Raw exo: raw exocentric frames in the history instead of the rendering; Chunk 0 only: rendering only in the first chunk. $^\dagger$EPE3D diverges because the geometry is inconsistent.}
\label{tab:ablation}
\small
\setlength{\tabcolsep}{2.5pt}
\setlength{\aboverulesep}{0pt}
\setlength{\belowrulesep}{0pt}
\renewcommand{\arraystretch}{1.1}
\resizebox{\linewidth}{!}{%
\begin{tabular}{lccccccc}
\toprule
Variant & LPIPS$\downarrow$ & PSNR$\uparrow$ & SSIM$\uparrow$ & DSim$\downarrow$ & AbsRel$\downarrow$ & FID$\downarrow$ & EPE3D$\downarrow$ \\
\midrule
Helios w/o exo & 0.522 & 13.93 & 0.284 & 0.286 & \second{0.186} & 87.8 & 2.683 \\
Raw exo & 0.523 & 13.92 & 0.298 & \second{0.243} & 0.194 & 95.8 & 78.68$^\dagger$ \\
Chunk 0 only & \second{0.499} & \second{14.47} & \second{0.306} & 0.267 & \second{0.186} & \second{82.8} & \second{2.017} \\
\rowcolor{oursbg}Full & \best{0.441} & \best{15.01} & \best{0.324} & \best{0.208} & \best{0.158} & \best{69.2} & \best{1.259} \\
\bottomrule
\end{tabular}}
\end{table}
\begin{figure*}[t]
  \centering
  \includegraphics[width=0.495\linewidth]{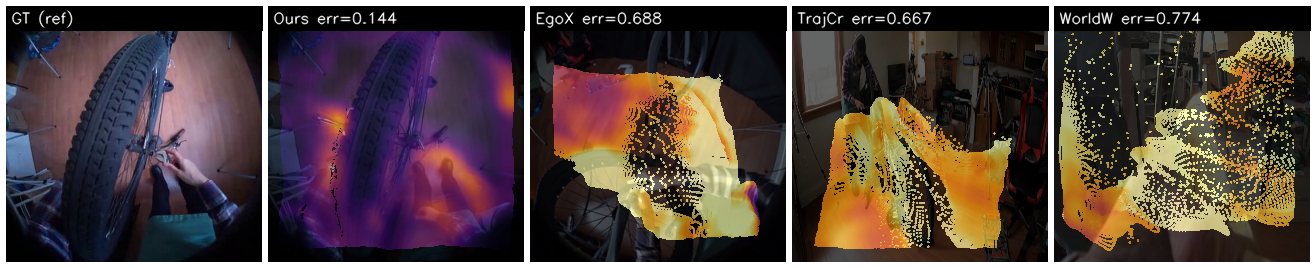}\hfill
  \includegraphics[width=0.495\linewidth]{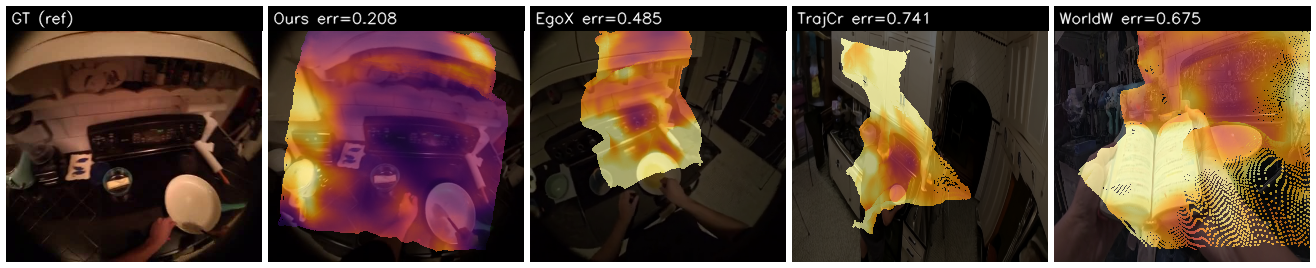}\\[2pt]
  \includegraphics[width=0.495\linewidth]{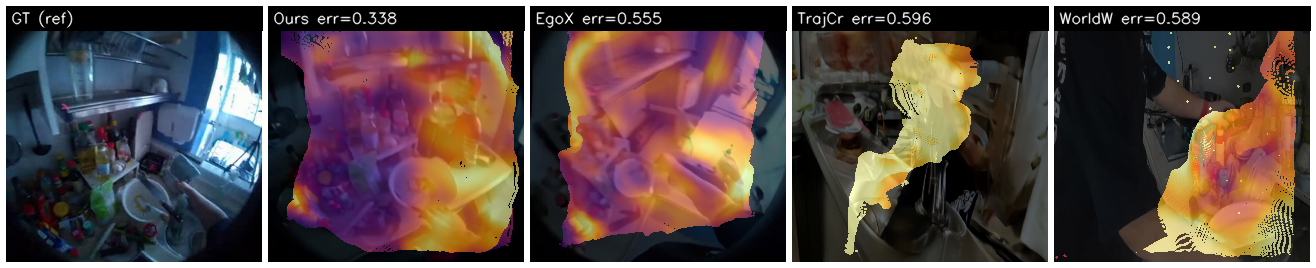}\hfill
  \includegraphics[width=0.495\linewidth]{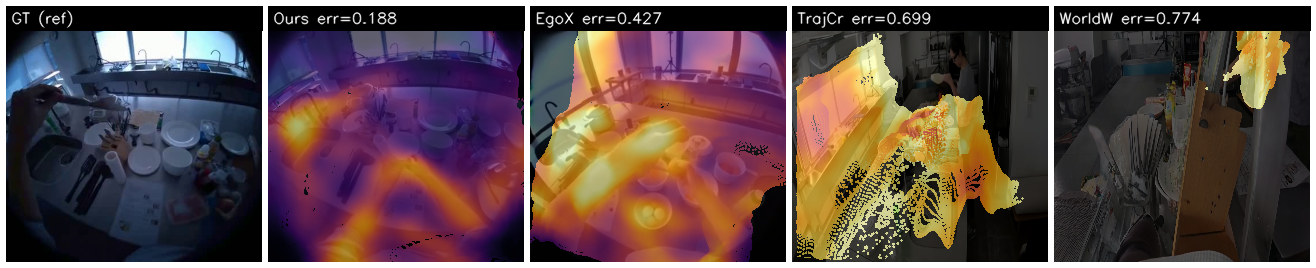}
  \caption{\textbf{Vistral has the lowest per-pixel error against the ground truth in all four cases.}
  For these cases, we overlay the MEt3R~\cite{asim2025met3r} error between each generated egocentric frame and the ground-truth frame (dark: consistent with the ground truth; warm: deviating). Dimmed regions have no valid correspondence and are excluded; the number above each frame is the mean error over colored pixels.}
  \label{fig:gtmet3r}
\end{figure*}
\begin{figure}[!tb]
  \centering
  \includegraphics[width=\linewidth]{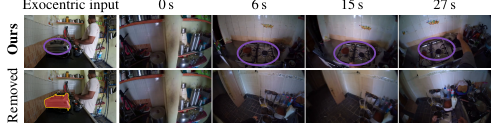}
  \vspace{-1.6em}
  \caption{\textbf{Counterfactual exocentric edit.}
  Removing the gas stove (highlighted) from the exocentric input removes it from the generated roll-out (Removed), whereas with the original input Vistral generates it consistently (Ours, circled).
  The stove lies outside the first egocentric frame (0\,s).}
  \label{fig:counterfactual}
\end{figure}

\paragraph{30-second roll-outs.}
Over full roll-outs (\cref{tab:unseen}), the largest gains are in visual quality, where FID drops from 102.3 to 69.2 relative to EgoX-AR, and in scene geometry, where every depth and normal error is lowest.
Its trajectory and rotation errors are also the lowest, including against baselines that receive the ground-truth trajectory, but its recovered trajectory ends furthest from the ground truth. Against the same backbone without exocentric input (Helios w/o exo, \cref{tab:ablation}), Vistral lowers FID from 87.8 to 69.2 and EPE3D from 2.683 to 1.259. Vistral also transfers the most exocentric content to the right place.
Two caveats apply: the reference geometry comes from Pi3, from the same family as the Pi3X geometry that conditions Vistral, and Transfer-correct scores only pixels covered by the warp, which Vistral receives directly.

\subsection{Qualitative Results}
\label{sec:qual}
\Cref{fig:qual} compares 30-second roll-outs on an unseen cooking scene.
Vistral preserves the layout of the real scene until the end of the roll-out, whereas EgoX-AR generates a different part of the kitchen and WorldWander changes the scene content between windows.
In \cref{fig:teaser}, objects outside the first egocentric frame but observed by the exocentric camera appear where they are, whereas the same backbone without exocentric input replaces or omits them.
\Cref{fig:gtmet3r} shows where each generation departs from the ground truth, using MEt3R~\cite{asim2025met3r} between each generated frame and the ground-truth egocentric frame rather than between two generated views, so the error measures fidelity to the true view.
In the four cases shown, Vistral has the lowest error and its error is confined to smaller regions, whereas the baselines deviate across large parts of their frames; the error is averaged only where MEt3R finds a correspondence with the ground truth, a region that is visibly smaller for the baselines.

\subsection{Ablation Study}
\label{sec:ablation}
To isolate how the exocentric observation is used, we train and roll out variants of the same backbone (\cref{tab:ablation}): 1)~without exocentric input (Helios w/o exo); 2)~with raw exocentric frames in the history instead of the rendering (Raw exo); and 3)~with the rendering only in the first chunk (Chunk 0 only).
Removing the exocentric input degrades every metric.
Raw exocentric frames do not substitute for the rendering: Raw exo is no better than Helios w/o exo on most metrics and worse in depth and FID, and its geometry is inconsistent enough that EPE3D diverges, so the gain comes from expressing the observation in the egocentric view rather than from an additional visual input.
Restricting the rendering to the first chunk recovers part of the gain but remains well below Full (EPE3D 2.017 \vs 1.259), so the grounding has to be provided to every chunk.
Qualitatively, Helios (our conditioning, no training) and Helios-1shot (LoRA trained on one take) drift in color and structure within seconds, and No sink diverges in the second half of the clip.
Only the full model stays close to the ground truth for all 30 seconds, so the sink and recent-history augmentation are needed to suppress autoregressive drift.
To test whether the generation follows the exocentric observation, we remove a gas stove that lies outside the first egocentric frame from the exocentric input (\cref{fig:counterfactual}).
With the original input, Vistral generates the stove where it appears in the ground truth; after the edit, it generates the counter without it, so the stove comes from the exocentric observation, not the learned prior.

\subsection{Efficiency}
\label{sec:efficiency}
Without a 3D cache, a 30-second clip takes 5.4 minutes end to end on one H100 GPU, including the Pi3X reconstruction, which is $1.9\times$ faster than the fastest baseline; with the 3D cache, it takes 1.7 minutes (\cref{fig:speed}).
\section{Limitations}
\label{sec:limitations}
First, Vistral is only as stable as its warp: with fast camera motion, the warp becomes sparse, unstable and heavily occluded, and the resulting artifacts propagate to later chunks.
Fast motion does not fully explain the object-level gap in \cref{tab:main}, which also appears on seen scenes; a likely contributor is the actor's own body, which is rendered into the warp from the exocentric viewpoint and can displace nearby objects.
Its recovered trajectory also ends furthest from the ground truth (highest FDE, \cref{tab:unseen}).
Second, we render the warp along the ground-truth egocentric trajectory, so the results assume a known head trajectory.
Finally, we do not evaluate hands separately, test only on Ego-Exo4D and remain slower than real time.
\section{Conclusion}
\label{sec:conclusion}
Vistral grounds streaming exo-to-ego generation in reality by lifting the exocentric video to 3D once and re-rendering it into every chunk of a frozen streaming video diffusion model, giving the best image fidelity and scene geometry over 30-second roll-outs.
{
    \small
    \bibliographystyle{ieeenat_fullname}
    \bibliography{main}
}

\end{document}